\documentclass[letterpaper]{article} % DO NOT CHANGE THIS
\usepackage[preprint]{aaai2027}  % DO NOT CHANGE THIS
\usepackage[hyphens]{url}  % DO NOT CHANGE THIS
\usepackage{graphicx} % DO NOT CHANGE THIS
\usepackage{natbib}  % DO NOT CHANGE THIS AND DO NOT ADD ANY OPTIONS TO IT
\usepackage{caption} % DO NOT CHANGE THIS AND DO NOT ADD ANY OPTIONS TO IT
\usepackage{algorithm}
\usepackage{algorithmic}
\usepackage{amsmath}
\usepackage{amssymb}
\usepackage{multirow}
\usepackage{pifont}

\usepackage{newfloat}
\usepackage{listings}
\DeclareCaptionStyle{ruled}{labelfont=normalfont,labelsep=colon,strut=off} % DO NOT CHANGE THIS
\floatstyle{ruled}
\newfloat{listing}{tb}{lst}{}
\floatname{listing}{Listing}

\usepackage{booktabs}

\title{ReInsGen: Visual Prior-Guided Layout-to-Image Generation for Remote Sensing}
\author{
    Yi Zuo\textsuperscript{\rm 1,2},
    Lingling Li\textsuperscript{\rm 1,2}\corresponding,
    Xiaowen Zhang\textsuperscript{\rm 1,2},
    Mengjia Wang\textsuperscript{\rm 1,2},
    Fang Liu\textsuperscript{\rm 1,2}
}
\affiliations{
    \textsuperscript{\rm 1}School of Artificial Intelligence, Xidian University, Xi'an, 710071, China\\
    \textsuperscript{\rm 2}Key Laboratory of Intelligent Perception and Image Understanding of Ministry of Education\\
    yiiizuo@163.com
}

\begin{document}

\maketitle

\begin{abstract}
    Layout-to-image generation can create annotated remote sensing imagery, yet existing methods often suffer from low-fidelity objects, structural distortions, and weak semantic consistency. More importantly, their generation capability is usually limited by category-level supervision available during training. We observe that remote sensing objects from the same category often share similar visual patterns across scenes. Based on this visual prior, we propose \textbf{ReInsGen}, a \textbf{Re}ference \textbf{In}stance-guided layout-to-image \textbf{Gen}eration framework for remote sensing imagery.
    ReInsGen takes a global description, object layouts, categories, and reference instances as conditions. Its Condition Encoder extracts complementary representations of category-layout information and reference appearance, while a Three-Branch Fusion Attention module injects text, category-layout, and instance conditions into the diffusion denoising process. To improve reference-target alignment, we introduce BBox-Aware Instance Token Routing to guide instance attention toward corresponding layout regions. We further propose Instance-Layer Adaptive Injection to adaptively control category-layout and instance guidance across denoising layers. A Prior-Guided Description Generation workflow based on Qwen-VL is also introduced to obtain informative scene descriptions.
    Across four remote sensing benchmarks, ReInsGen improves object fidelity and can generate objects from classes withheld from category-layout supervision when reference crops are available.
\end{abstract}

\begin{links}
    \link{Project page}{https://reinsgen.github.io/}
\end{links}

\section{Introduction}

Diffusion models~\cite{ho2020denoising,yang2023diffusion,croitoru2023diffusion} have shown strong capabilities in controllable image generation~\cite{huang2025diffusion,zuo2024edit}, conditioned on text~\cite{peebles2023scalable}, layouts~\cite{xiang2025instanceassemble}, and depth maps~\cite{zhang2023adding}.
Given the limited labeled remote sensing data~\cite{zuo2024robust,lu2025uncertainty} and expensive annotation process, diffusion-based generation provides a promising way to construct scalable annotated datasets.
However, remote sensing images exhibit unique characteristics, including overhead viewpoints, small objects, and complex backgrounds, requiring specialized generation methods.

\begin{figure*}[t]
  \centering
  \includegraphics[width=1\linewidth]{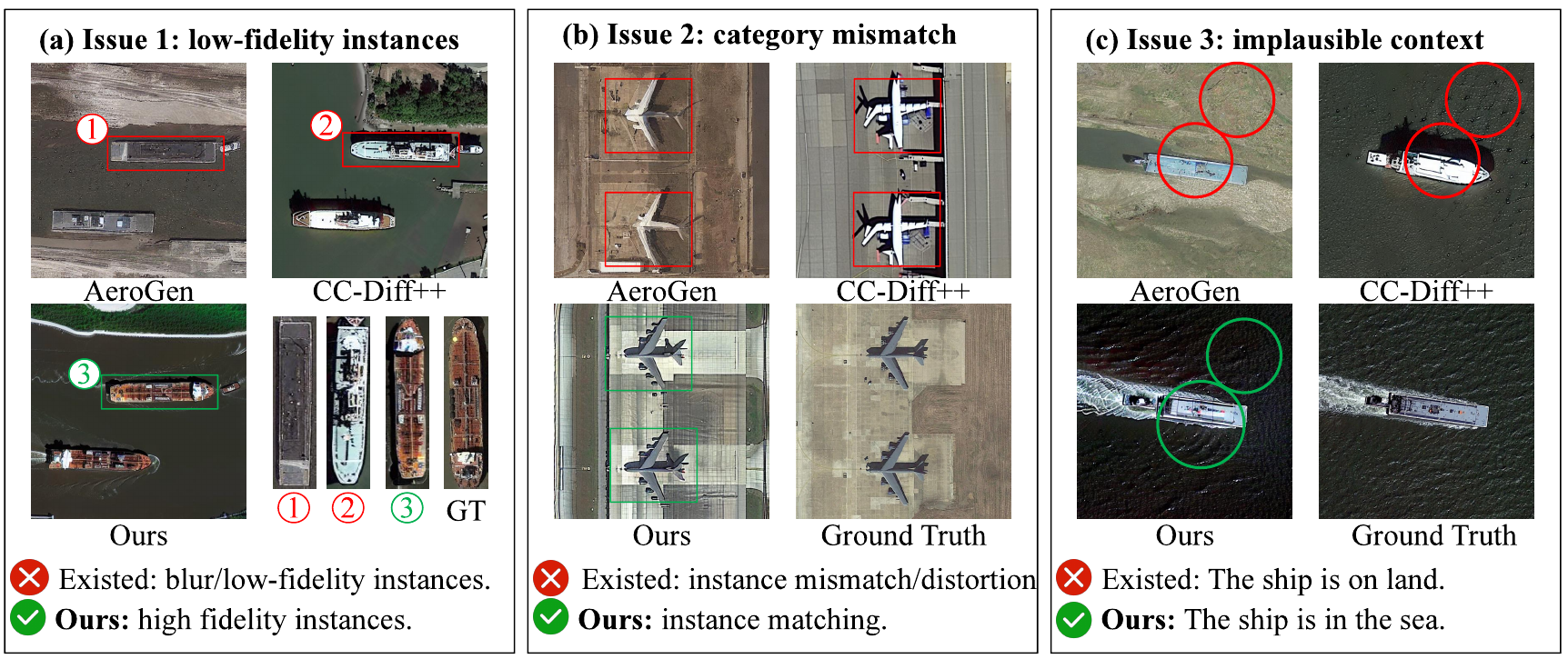}
  \caption{Layout-conditioned generation errors include (a) blurred objects, (b) category mismatch, and (c) implausible context.}
  \label{fig:question}
\end{figure*}

Existing remote sensing image generation methods~\cite{sebaq2024rsdiff,tang2024crs,yu2024metaearth} mainly rely on text descriptions or visual conditions such as edges and depth maps. However, they lack explicit object-level annotations, limiting their applicability for detection-oriented data generation~\cite{yolov8_ultralytics,wang2024satellite,xie2021oriented}.
Recent layout-to-image (L2I) methods~\cite{zhang2024cc,tang2025aerogen,zhang2025cc,ye2026object, bao2026envisioning,zhao2026anyband} address this limitation by generating images conditioned on bounding boxes and category labels. 
Fig.~\ref{fig:question} shows three failures that a layout alone leaves unresolved: ships lose their outlines, an object in an airplane box has the wrong appearance, and a ship appears on land. A box specifies where to draw an object, but its coordinates and class name say little about the object's visual details or its surroundings. Learning those details from class labels becomes especially difficult when boxes and labels for a class are withheld during generator training. In overhead imagery, objects of the same class often share recognizable shapes across scenes. The same reference crop can thus guide appearance across layouts.

We propose \textbf{ReInsGen}, a \textbf{Re}ference \textbf{In}stance-guided layout-to-image \textbf{Gen}eration framework for remote sensing imagery. To preserve details such as ship outlines, ReInsGen encodes each reference crop into spatial tokens. A category-layout branch specifies which object belongs in each box, and box-aware routing guides the corresponding region toward that object's reference tokens. To place objects in plausible surroundings, prior-guided description generation (PDG) uses Qwen-VL~\cite{bai2025qwen2} to supply scene context. Three-branch attention combines text, category-layout, and reference features, with learned layer-wise weights for the latter two. We evaluate whether these reusable visual cues also support generation when reference crops are available for classes withheld from category-layout supervision.
In summary, our contributions are as follows:
\begin{itemize}

    \item We propose ReInsGen, a reference-instance-guided layout-to-image framework for remote sensing imagery that improves fidelity and controllability, including when reference crops are available for classes whose boxes and labels are withheld from generator training.

    \item We design a Condition Encoder and Three-Branch Fusion Attention to integrate reference appearance, category-layout, and text conditions, with BBox-Aware Instance Token Routing and Instance-Layer Adaptive Injection for better condition alignment.

    \item We introduce a Prior-Guided Description Generation workflow that leverages Qwen-VL and dataset annotations to generate informative scene descriptions.

\end{itemize}

\section{Related Work}

\begin{figure*}[t]
  \centering
  \includegraphics[width=1\linewidth]{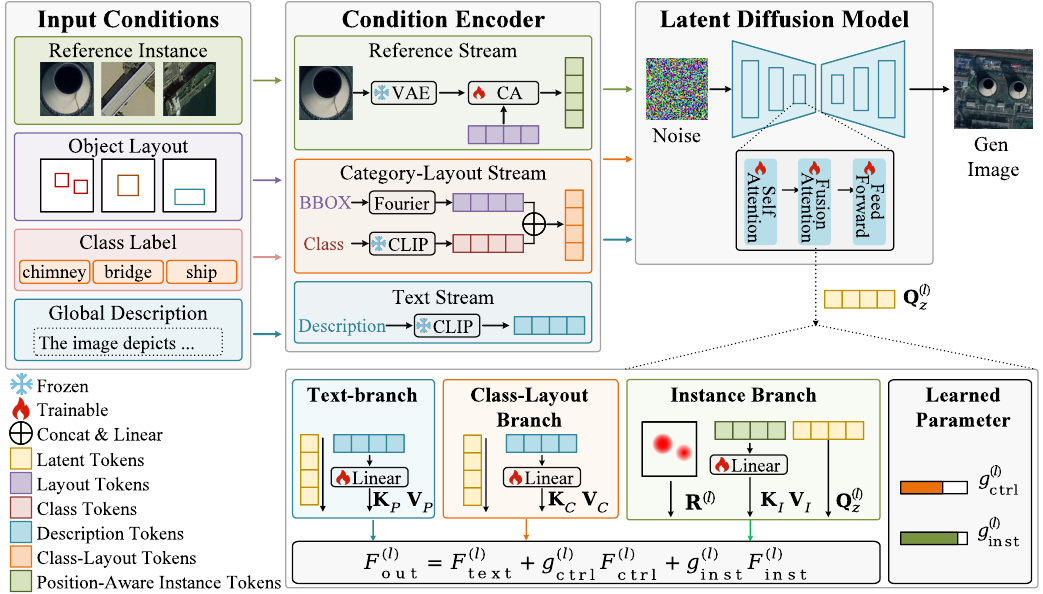}
  \caption{Overview of ReInsGen. The framework consists of a Condition Encoder and a diffusion UNet with Three-Branch Fusion Attention. The Condition Encoder encodes layouts, categories, and reference instances, while Three-Branch Fusion Attention injects text, category-layout, and instance conditions into the denoising process.}
  \label{fig:framework}
\end{figure*}

\subsection{Controllable Image Generation}

Text-to-image diffusion models~\cite{rombach2022high,peebles2023scalable,esser2024scaling} have achieved remarkable success in generating diverse and high-quality images from text prompts. However, text conditions provide only high-level semantic guidance and lack precise control over object layouts, attributes, and fine-grained details.
To improve controllability, various methods introduce additional conditions into diffusion models. ControlNet~\cite{zhang2023adding} enables precise alignment with conditions such as edges, depth maps, and human poses through additional encoder structures, while T2I-Adapter~\cite{mou2024t2i} achieves efficient conditional control with adapters. Other approaches~\cite{ye2023ip,hertz2023prompttoprompt,ruiz2022dreambooth} incorporate reference images through adapter modules or attention-based injection to preserve visual characteristics. Layout-based methods~\cite{zheng2023layoutdiffusion,li2023gligen,wang2024instancediffusion,zhang2025creatilayout,wang2025stay} further provide explicit control over object positions, sizes, and categories using bounding boxes or semantic layouts.
These methods primarily target natural images. In overhead imagery, object scales vary widely and densely packed instances make it difficult to assign appearance cues to the correct region~\cite{liu2024diffusion}.

\subsection{Remote Sensing Image Generation}

Due to limited annotated remote sensing data and costly labeling processes, researchers have explored generative models to create synthetic training samples. Most existing works~\cite{khanna2024diffusionsat,yang2025mmo,liu2025text2earth} focus on text-guided generation. RSDiff~\cite{sebaq2024rsdiff} and T2I-MHN~\cite{xu2023txt2img} generate remote sensing images from textual descriptions, while DiffusionSat~\cite{khanna2024diffusionsat} incorporates geographic metadata and location information to improve generation quality. Crs-diff~\cite{tang2024crs} further introduces a two-branch architecture to process multiple control signals, including depth information, sketches, and segmentation masks.
To achieve more precise spatial control, AeroGen~\cite{tang2025aerogen} proposes layout-controlled remote sensing image generation by conditioning on bounding box layouts, text descriptions, and category labels. CC-Diff++~\cite{zhang2025cc} introduces masking-based attention to model interactions between foreground objects and backgrounds, improving semantic coherence. OTD-GAN~\cite{zhao2025remote} decouples object and text conditions for high-fidelity generation, while OF-Diff~\cite{ye2026object} employs online distillation to improve alignment between layouts and generated objects.
MS-Diffusion~\cite{wang2025msdiffusion} jointly resamples subject and box features, while InstanceAssemble~\cite{xiang2025instanceassemble} assembles object instances. ReInsGen keeps reference appearance and category-layout features in separate branches and routes each reference to its target region using a box-dependent attention bias.

\section{Method}

\subsection{Overview}
As shown in Fig.~\ref{fig:framework}, ReInsGen is a reference-instance-guided layout-to-image framework for remote sensing imagery. The model takes four types of conditions: a global description $P$, object layouts $\mathbf{L}=\{\mathbf{l}_i\}_{i=1}^{N}$, category labels $\mathbf{C}=\{c_i\}_{i=1}^{N}$, and reference instances $\mathbf{I}=\{I_i\}_{i=1}^{N}$. Each triplet $(\mathbf{l}_i,c_i,I_i)$ describes the target position, object category, and visual exemplar of the $i$-th instance. During training, we crop each reference instance from its annotated box in the corresponding training image. At inference, we sample a same-class crop from the training split using only the requested class and box geometry. With $r=w/h$, we sample randomly among candidates satisfying $0.8\leq r_{\mathrm{ref}}/r_{\mathrm{target}}\leq1.25$. When no candidate falls within this interval, we draw randomly from the ten closest same-class training crops by aspect ratio.

\subsection{Condition Encoder}
\label{sec:cond_encoder}

\begin{table*}[t]
  \centering
  {
  \setlength{\tabcolsep}{4pt}
  \begin{tabular}{@{}llcccccc@{}}
    \toprule
    \multirow{2}{*}{Dataset} & \multirow{2}{*}{Method}
    & \multirow{2}{*}{FID$\downarrow$}
    & \multirow{2}{*}{CLIPScore$\uparrow$}
    & \multirow{2}{*}{R.sim$\uparrow$}
    & \multicolumn{3}{c}{YOLOScore} \\
    \cmidrule(lr){6-8}
    & & & & & mAP$_{50:95}\uparrow$ & mAP$_{50}\uparrow$ & mAP$_{75}\uparrow$ \\
    \midrule

    \multirow{7}{*}{DIOR-H}
      & GLIGEN (image)~\cite{li2023gligen} & 48.13 & 0.2222 & 0.880 & 25.7 & 50.1 & 29.0 \\
      & LayoutDiffusion~\cite{zheng2023layoutdiffusion} & 66.02 & 0.2122 & --- & 24.2 & 40.9 & 22.3 \\
      & AeroGen~\cite{tang2025aerogen} & 45.07 & 0.2192 & --- & 27.4 & 45.8 & 29.6 \\
      & MS-Diffusion~\cite{wang2025msdiffusion} & 65.20 & 0.2417 & 0.871 & 25.5 & 50.6 & 23.9 \\
      & InstanceAssemble~\cite{xiang2025instanceassemble} & 53.61 & \textbf{0.2481} & 0.863 & 13.1 & 24.9 & 12.4 \\
      & MUSE~\cite{peng2025muse} & 50.93 & 0.2353 & 0.892 & 22.0 & 46.8 & 17.6 \\
      & Ours & \textbf{42.13} & 0.2465 & \textbf{0.894} & \textbf{34.4} & \textbf{60.8} & \textbf{35.0} \\
    \midrule

    \multirow{3}{*}{DIOR-O}
      & AeroGen~\cite{tang2025aerogen} & 58.14 & 0.2118 & --- & 26.4 & 43.7 & 28.6 \\
      & CC-Diff++~\cite{zhang2025cc} & 49.62 & 0.2223 & --- & 30.9 & 53.4 & 31.3 \\
      & Ours & \textbf{40.13} & \textbf{0.2443} & --- & \textbf{32.3} & \textbf{54.9} & \textbf{33.0} \\
    \midrule

    \multirow{3}{*}{DIOR-RSVG}
      & AeroGen~\cite{tang2025aerogen} & 42.38 & 0.2176 & --- & 15.9 & 26.1 & 17.5 \\
      & CC-Diff++~\cite{zhang2025cc} & 58.56 & 0.2265 & --- & 28.9 & 49.2 & 30.7 \\
      & Ours & \textbf{37.74} & \textbf{0.2417} & --- & \textbf{29.3} & \textbf{52.6} & \textbf{33.1} \\
    \midrule

    \multirow{6}{*}{DOTA}
      & AeroGen~\cite{tang2025aerogen} & 33.77 & 0.2371 & --- & 21.0 & 37.7 & 19.4 \\
      & CC-Diff++~\cite{zhang2025cc} & 46.09 & 0.2319 & --- & 22.5 & 36.2 & 20.2 \\
      & MS-Diffusion~\cite{wang2025msdiffusion} & 46.82 & 0.2362 & 0.908 & 13.8 & 19.8 & 12.7 \\
      & InstanceAssemble~\cite{xiang2025instanceassemble} & 84.27 & \textbf{0.2438} & 0.903 & 13.2 & 17.2 & 12.6 \\
      & MUSE~\cite{peng2025muse} & 50.93 & 0.2059 & \textbf{0.929} & 16.6 & 28.0 & 13.6 \\
      & Ours & \textbf{31.31} & 0.2397 & 0.923 & \textbf{24.1} & \textbf{39.9} & \textbf{21.7} \\

    \bottomrule
  \end{tabular}
  }
  \caption{Generation quality and object fidelity. GLIGEN (image) uses reference-image grounding. R.sim measures appearance agreement with the assigned reference crop. Dashes indicate inapplicable or unreported scores.}
  \label{tab:quantitative_results}
\end{table*}

The Condition Encoder constructs object-level conditions by encoding object layouts, categories, and reference instances. Each object layout $\mathbf{l}_i$ is represented by four vertices:
\begin{equation}
    \mathbf{l}_i =
    [(x_{i,1},y_{i,1}), (x_{i,2},y_{i,2}),
     (x_{i,3},y_{i,3}), (x_{i,4},y_{i,4})],
    \label{eq:layout_tuple}
\end{equation}
where the vertices describe an HBB or OBB in image coordinates. We flatten each layout into an 8-dimensional vector and encode it with Fourier positional features:
\begin{equation}
    \mathbf{L}_{\gamma}=\operatorname{Fourier}(\mathbf{L}),
    \label{eq:layout_encoding}
\end{equation}
where $\mathbf{L}_{\gamma}\in\mathbb{R}^{B\times N\times d_l}$ captures object location, scale, and orientation.
For reference instances, a frozen VAE encoder~\cite{kingma2013auto} extracts latent features. A convolutional projection and 2D positional encoding then convert them into spatial instance tokens:
\begin{equation}
    \mathbf{I}_{\mathrm{pe}}=
    \operatorname{PosEnc}_{2\mathrm{D}}
    \left(
    \operatorname{Conv}
    \left(
    \mathcal{E}_{\mathrm{VAE}}(\mathbf{I})
    \right)
    \right),
    \label{eq:instance_encoding}
\end{equation}
where $\mathbf{I}_{\mathrm{pe}}\in\mathbb{R}^{B\times N\times T\times d}$ contains $T$ tokens for each reference instance. 
For instance $i$, we project its layout encoding to a single key/value token and add the resulting geometry features to its reference tokens:
\begin{equation}
    \mathbf{I}_{\mathrm{emb},i}
    = \operatorname{LN}\!\left(\mathbf{I}_{\mathrm{pe},i}
       + \operatorname{MHA}(\mathbf{I}_{\mathrm{pe},i},
                            \phi(\mathbf{L}_{\gamma,i}),\phi(\mathbf{L}_{\gamma,i}))\right),
\label{eq:instance_layout_fusion}
\end{equation}
where $\phi$ projects the layout, MHA denotes multi-head attention, and LN denotes layer normalization. One layout token supplies geometry to all reference tokens of instance $i$. The residual preserves the appearance of each token.

In parallel, each category label $c_i$ is mapped to an embedding $\mathbf{e}_{c_i}$. We combine category semantics with geometric information and project them into category-layout tokens:
\begin{equation}
    \mathbf{C}_{\mathrm{emb}}=
    \operatorname{MLP}
    \left(
    \operatorname{Concat}(\mathbf{E}_{C},\mathbf{L}_{\gamma})
    \right),
    \label{eq:category_layout_encoding}
\end{equation}
where $\mathbf{E}_{C}=\{\mathbf{e}_{c_i}\}_{i=1}^{N}$. Thus, $\mathbf{C}_{\mathrm{emb}}$ provides object identity and geometry, while $\mathbf{I}_{\mathrm{emb}}$ provides reference appearance.

\subsection{Three-Branch Fusion Attention}
\label{sec:fusion_attention}

Three-Branch Fusion Attention injects ReInsGen conditions into the diffusion UNet. At layer $l$, let $\mathbf{Z}^{(l)}\in\mathbb{R}^{B\times S_l\times d}$ denote the flattened latent feature, where $S_l=H_lW_l$. The latent queries $\mathbf{Q}_{z}^{(l)}$ attend to three condition sources:
\begin{align}
    \mathbf{F}_{\mathrm{text}}^{(l)}
    &=\operatorname{Attn}\left(\mathbf{Q}_{z}^{(l)},\mathbf{K}_{P},\mathbf{V}_{P}\right), \\
    \mathbf{F}_{\mathrm{ctrl}}^{(l)}
    &=\operatorname{Attn}\left(\mathbf{Q}_{z}^{(l)},\mathbf{K}_{C},\mathbf{V}_{C}\right), \\
    \mathbf{F}_{\mathrm{inst}}^{(l)}
    &=\operatorname{Attn}\left(\mathbf{Q}_{z}^{(l)},\mathbf{K}_{I},\mathbf{V}_{I}\right),
    \label{eq:three_branch_attention}
\end{align}
where $(\mathbf{K}_{P},\mathbf{V}_{P})$, $(\mathbf{K}_{C},\mathbf{V}_{C})$, and $(\mathbf{K}_{I},\mathbf{V}_{I})$ are projected from the CLIP text embedding of $P$, $\mathbf{C}_{\mathrm{emb}}$, and $\mathbf{I}_{\mathrm{emb}}$, respectively. The branches encode scene context, object identity and geometry, and reference appearance, respectively.

\paragraph{BBox-Aware Instance Token Routing.}

To reduce irrelevant instance attention, we introduce a layout-derived bias into the instance branch. For query position $q$ and instance $i$:
\begin{equation}
    r_{q,i}=
    \begin{cases}
        0, & q\ \text{lies inside or near } \mathbf{l}_i, \\
        \gamma, & \text{otherwise},
    \end{cases}
    \qquad \gamma<0.
    \label{eq:routing_bias}
\end{equation}
The bias is repeated over the $T$ tokens of instance $i$, producing $\mathbf{R}^{(l)}\in\mathbb{R}^{S_l\times NT}$. The routed instance branch becomes
\begin{equation}
    \mathbf{F}_{\mathrm{inst}}^{(l)}=
    \operatorname{Softmax}
    \left(
    \frac{\mathbf{Q}_{z}^{(l)}\mathbf{K}_{I}^{\top}}{\sqrt{d}}
    +\mathbf{R}^{(l)}
    \right)\mathbf{V}_{I}.
    \label{eq:routed_instance_attention}
\end{equation}
This routing encourages queries to attend to their corresponding reference instances while maintaining context.

\paragraph{Instance-Layer Adaptive Injection.}
After obtaining the three branch outputs, ReInsGen combines them with learnable layer-wise gates:
\begin{equation}
    \mathbf{F}_{\mathrm{out}}^{(l)}=
    \mathbf{F}_{\mathrm{text}}^{(l)}
    +g_{\mathrm{ctrl}}^{(l)}\mathbf{F}_{\mathrm{ctrl}}^{(l)}
    +g_{\mathrm{inst}}^{(l)}\mathbf{F}_{\mathrm{inst}}^{(l)}.
    \label{eq:adaptive_injection}
\end{equation}
Each fusion layer learns two gates, $g=2\operatorname{sigmoid}(a)$, which remain fixed at inference. We initialize the raw parameters $a_{\mathrm{ctrl}}$ and $a_{\mathrm{inst}}$ to 1.0 and 0.5 before applying the sigmoid.

\subsection{Prior-Guided Description Generation Workflow}
\label{sec:ERID}
\begin{figure}[t]
  \centering
  \includegraphics[width=1\linewidth]{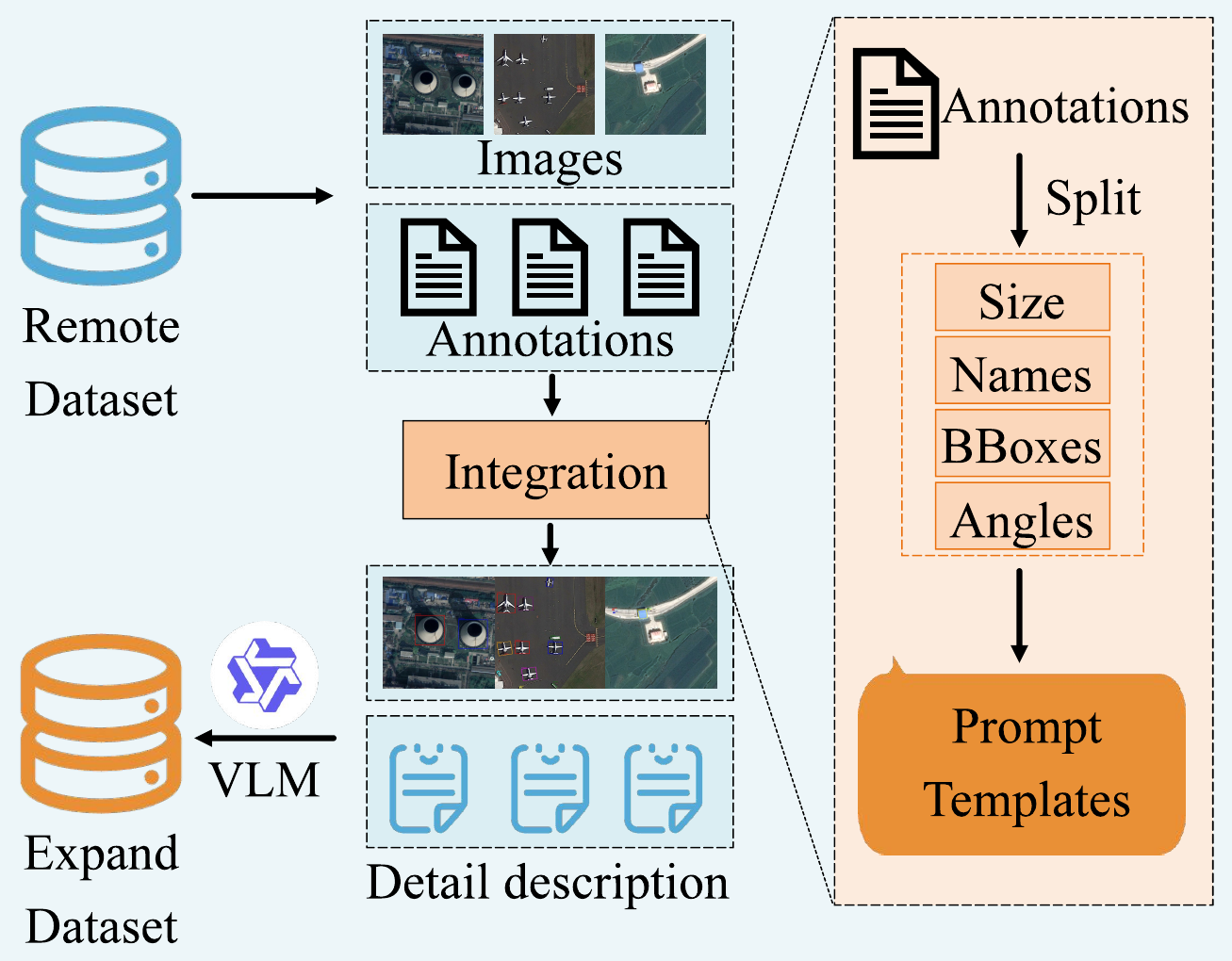}
  \caption{Offline training caption generation with Qwen-VL.}
  \label{fig:qwendata}
\end{figure}

Remote sensing datasets usually provide object labels and boxes but lack detailed image-level descriptions. PDG converts these annotations into a global description used by the text branch, as shown in Fig.~\ref{fig:qwendata}. For each image, we collect an annotation summary
\begin{equation}
    \mathbf{A}=\{(c_i,\mathbf{l}_i,\mathbf{o}_i,\mathbf{s}_i)\}_{i=1}^{N},
    \label{eq:annotation_summary}
\end{equation}
where $\mathbf{o}_i$ denotes orientation-related information and $\mathbf{s}_i$ denotes coarse spatial location or relation. The box annotations determine counts, centers, sizes, and coarse positions. For oriented boxes, we derive orientation from the vertices. Given a training image $X$ and its annotation summary $\mathbf A$, we generate a description offline using Qwen-VL~\cite{bai2025qwen2}:
\begin{equation}
    P_{\mathrm{train}} =
    \operatorname{QwenVL}(X,\operatorname{Template}(\mathbf A)).
    \label{eq:pdg_prompt}
\end{equation}
At evaluation, we derive the shared text solely from target boxes and classes. ReInsGen encodes it with frozen CLIP.

\begin{figure*}[t]
  \centering
  \includegraphics[width=1\linewidth]{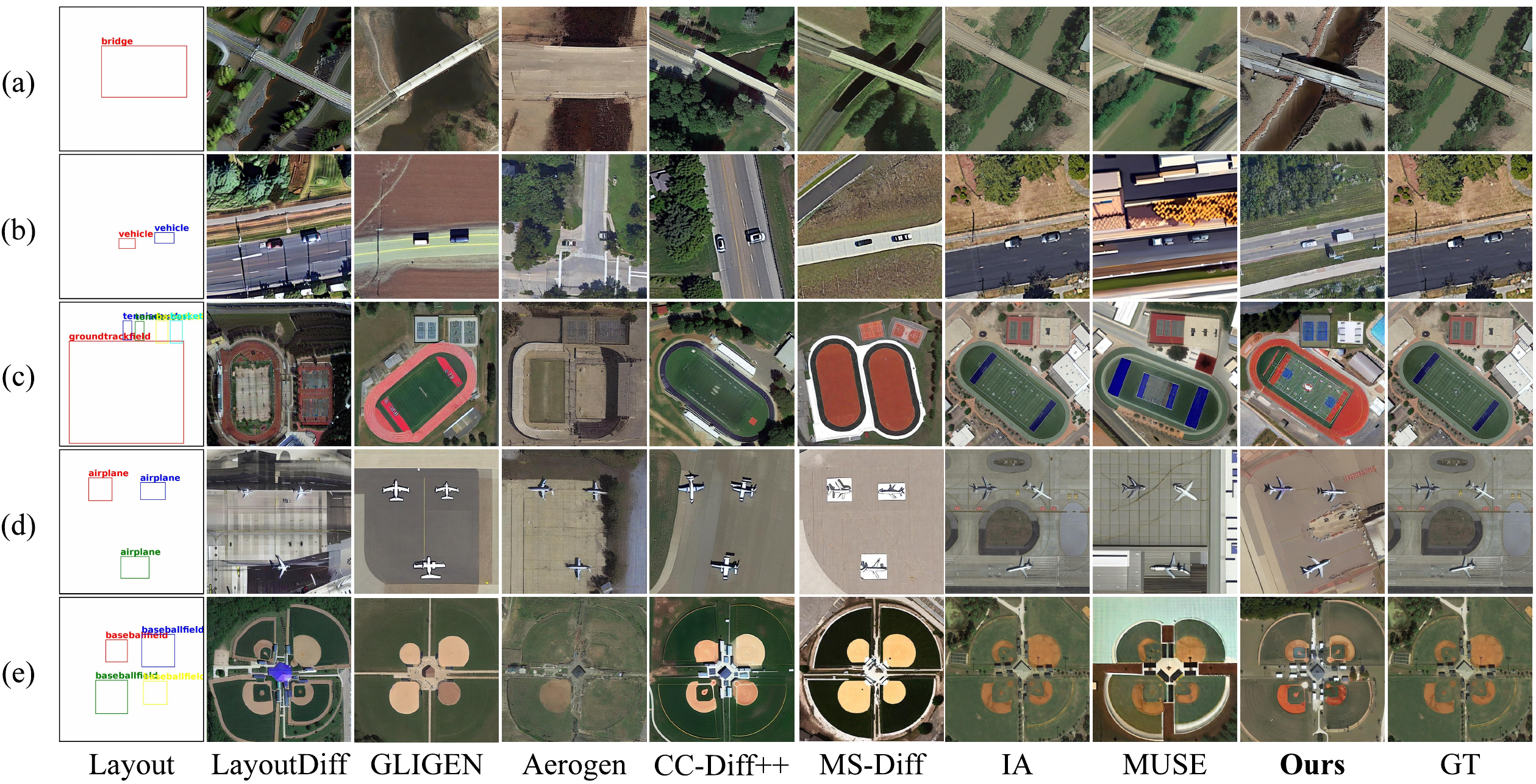}
  \caption{Qualitative comparison on matched layouts. GLIGEN (image) uses reference-image grounding. GT shows the corresponding real images. Ours produces objects with better visual fidelity, semantic consistency, and spatial alignment.}
  \label{fig:qualitative_results}
\end{figure*}
\begin{figure}[t]
  \centering
  \includegraphics[width=1\linewidth]{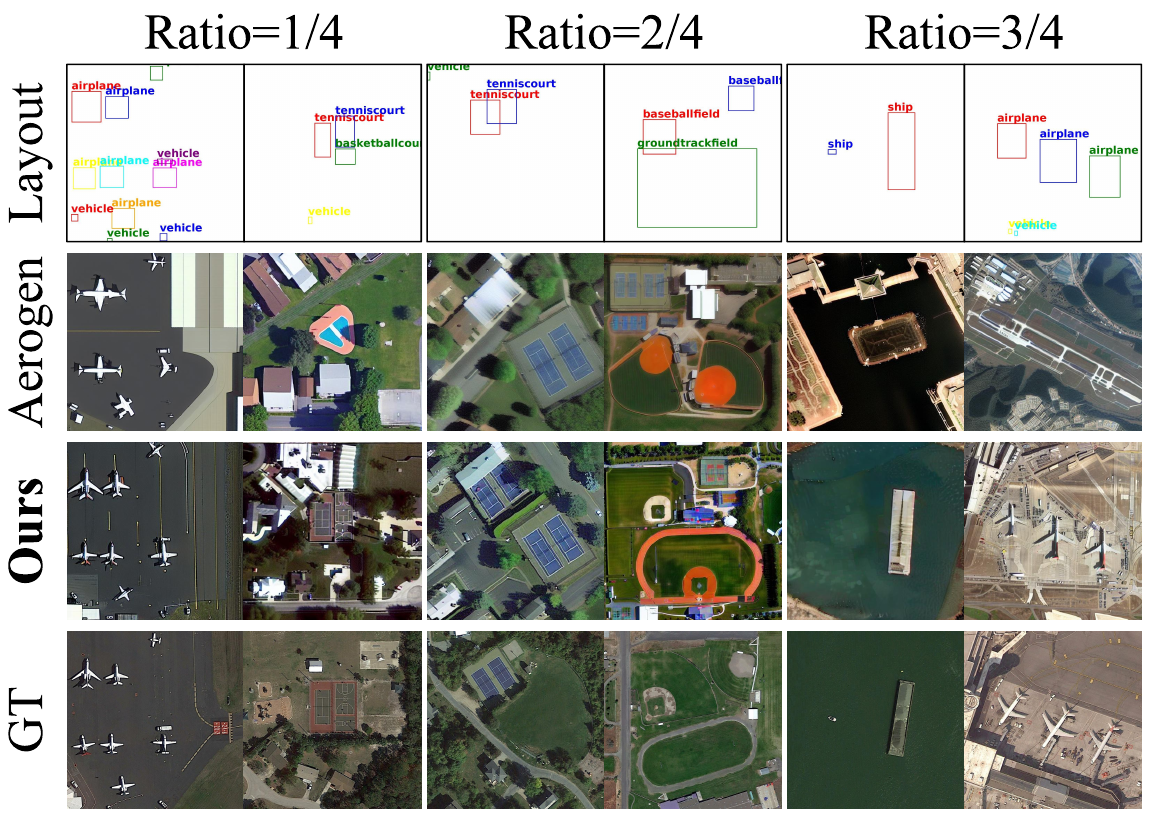}
  \caption{DIOR-H generation when 1/4, 2/4, or 3/4 of the classes are withheld from category-layout supervision. Each column compares the two methods on the same layout. ReInsGen retains access to reference crops collected before removing the boxes and labels of the withheld classes.}
  \label{fig:ood}
\end{figure}

\section{Experiments}
\begin{table}[t]
  \centering
  {
  \small
  \setlength{\tabcolsep}{3pt}
  \begin{tabular}{@{}lccccc@{}}
    \toprule
    \multirow{2}{*}{Method}
    & \multirow{2}{*}{Prec.$\uparrow$} 
    & \multirow{2}{*}{Rec.$\uparrow$}
    & \multicolumn{3}{c}{Detection AP} \\
    \cmidrule(lr){4-6}
    & & & mAP$\uparrow$ & mAP$_{50}\uparrow$ & mAP$_{75}\uparrow$ \\
    \midrule
    Baseline   & 0.736 & 0.486 & 43.2 & 62.8 & 47.4 \\
    LayoutDiff & 0.735 & 0.499 & 44.8 & 62.3 & 48.2 \\
    GLIGEN (image)     & --- & --- & --- & --- & --- \\
    AeroGen    & 0.741 & 0.516 & 45.6 & 65.2 & 50.5 \\
    MS-Diffusion    & 0.734 & 0.468 & 46.1 & 65.9 & 50.1 \\
    InstanceAssemble    & 0.726 & 0.445 & 43.7 & 65.7 & 47.3 \\
    MUSE    & 0.736 & 0.471 & 45.5 & 48.4 & 35.0 \\
    Ours       & \textbf{0.762} & \textbf{0.527} & \textbf{47.8} & \textbf{66.7} & \textbf{52.1} \\
    \bottomrule
  \end{tabular}
  }
  \caption{Downstream detection on DIOR. Baseline uses only the real training images. For each generator, the detector is retrained after adding an equal number of synthetic images.}
  \label{tab:trainability}
\end{table}
\begin{table}[t]
  \centering
  {
  \small
  \setlength{\tabcolsep}{2pt}
  \begin{tabular}{@{}llccccc@{}}
    \toprule
    \multirow{2}{*}{Ratio} & \multirow{2}{*}{Method}
    & \multirow{2}{*}{FID$\downarrow$}
    & \multirow{2}{*}{CLIP$\uparrow$}
    & \multicolumn{3}{c}{YOLOScore} \\
    \cmidrule(lr){5-7}
    & & & & mAP$\uparrow$ & mAP$_{50}\uparrow$ & mAP$_{75}\uparrow$ \\
    \midrule

    \multicolumn{7}{c}{\textit{DIOR-H}} \\
    \midrule
    \multirow{2}{*}{3/4}
      & AeroGen & \textbf{72.31} & 0.2404 & 7.6/2.7 & 17.4 & 5.8 \\
      & Ours    & 100.95 & \textbf{0.2465} & \textbf{15.9/11.4} & \textbf{32.5} & \textbf{14.1} \\
    \cmidrule(lr){1-7}
    \multirow{2}{*}{2/4}
      & AeroGen & 55.73 & 0.2344 & 17.5/11.4 & 36.6 & 15.7 \\
      & Ours    & \textbf{48.75} & \textbf{0.2460} & \textbf{24.7/25.5} & \textbf{48.1} & \textbf{22.7} \\
    \cmidrule(lr){1-7}
    \multirow{2}{*}{1/4}
      & AeroGen & 57.78 & 0.2330 & 20.9/6.7 & 39.5 & 20.5 \\
      & Ours    & \textbf{48.03} & \textbf{0.2446} & \textbf{27.2/28.7} & \textbf{49.2} & \textbf{26.9} \\
    \cmidrule(lr){1-7}
    \multirow{2}{*}{0/4}
      & AeroGen & 45.07 & 0.2192 & 27.4 & 45.8 & 29.6 \\
      & Ours    & \textbf{42.13} & \textbf{0.2465} & \textbf{34.4} & \textbf{60.8} & \textbf{35.0} \\

    \midrule
    \multicolumn{7}{c}{\textit{DOTA}} \\
    \midrule
    \multirow{2}{*}{3/4}
      & AeroGen & 47.83 & 0.2467 & 5.3 & 11.0 & 4.6 \\
      & Ours    & \textbf{47.41} & \textbf{0.2469} & \textbf{11.1} & \textbf{17.9} & \textbf{8.4} \\
    \cmidrule(lr){1-7}
    \multirow{2}{*}{2/4}
      & AeroGen & \textbf{46.53} & \textbf{0.2430} & 11.3 & 22.7 & 9.6 \\
      & Ours    & 48.03 & 0.2425 & \textbf{15.2} & \textbf{27.7} & \textbf{13.6} \\
    \cmidrule(lr){1-7}
    \multirow{2}{*}{1/4}
      & AeroGen & 45.23 & 0.2360 & 18.2 & 33.4 & 16.2 \\
      & Ours    & \textbf{44.80} & \textbf{0.2361} & \textbf{19.5} & \textbf{35.9} & \textbf{18.6} \\
    \cmidrule(lr){1-7}
    \multirow{2}{*}{0/4}
      & AeroGen & 33.77 & 0.2371 & 21.0 & 37.7 & 19.4 \\
      & Ours    & \textbf{31.31} & \textbf{0.2397} & \textbf{24.1} & \textbf{39.9} & \textbf{21.7} \\

    \bottomrule
  \end{tabular}
  }
  \caption{Generation under withheld category-layout supervision. Ratio denotes the fraction of classes withheld from supervision. Paired DIOR-H mAP entries report all-class / withheld-class scores. At 0/4 and on DOTA, mAP covers all classes. All other detection metrics use all classes.}
  \label{tab:ood}
\end{table}

\subsection{Experimental Settings}

\paragraph{Dataset.}
To evaluate the generation fidelity of ReInsGen and the trainability of generated images for object detection, we conduct experiments on four datasets: DIOR-H~\cite{LI2020296}, DIOR-O~\cite{cheng2022anchor}, DIOR-RSVG~\cite{zhan2023rsvg}, and DOTA~\cite{xia2018dota}.

DIOR-H and DIOR-O are remote sensing object detection datasets containing 20 categories, with 5,862 training images, 5,863 validation images, and 11,738 test images. They share the same image data but differ in annotation formats: DIOR-H provides horizontal bounding boxes, while DIOR-O uses oriented bounding boxes. Based on DIOR, DIOR-RSVG extends the dataset for visual grounding tasks. DOTA contains 15 categories and 2,806 aerial images, following a split ratio of 1/2, 1/6, and 1/3 for training, validation, and testing.

\paragraph{Implementation Details.}
We train ReInsGen for 30,000 iterations on each dataset using AdamW with a learning rate of $1\times10^{-5}$, a batch size of 8, and images resized to $512\times512$. The model is initialized from Stable Diffusion v1.5, with the VAE and CLIP text encoder frozen. The Condition Encoder and the newly introduced attention modules are optimized jointly with the denoising UNet. All ablations use these settings unless specified. Inference uses 50 denoising steps.

\paragraph{Comparative Methods.}
We compare ReInsGen with MS-Diffusion~\cite{wang2025msdiffusion}, InstanceAssemble~\cite{xiang2025instanceassemble}, and MUSE~\cite{peng2025muse}, three reference-conditioned methods that we fine-tune for the same duration. We also evaluate GLIGEN~\cite{li2023gligen}, LayoutDiffusion~\cite{zheng2023layoutdiffusion}, and the remote sensing methods AeroGen~\cite{tang2025aerogen} and CC-Diff++~\cite{zhang2025cc}. GLIGEN uses reference-image grounding on DIOR-H. All methods receive the same PDG text, and reference-conditioned methods receive the same assigned crops.

\paragraph{Evaluation Metrics.}
FID~\cite{heusel2017gans} measures distributional similarity between generated and real images. CLIPScore~\cite{radford2021learning} measures image--text alignment. For YOLOScore~\cite{tang2025aerogen}, a fixed detector scores generated objects against their input boxes and labels. We use YOLOv8~\cite{yolov8_ultralytics} for horizontal boxes and Oriented R-CNN~\cite{xie2021oriented} for oriented boxes. For downstream Detection AP~\cite{zhang2025cc}, we retrain the detector on the specified data and test on real images. For R.sim, we crop each generated object at its target box and average its CLIP image-embedding cosine similarity to the assigned reference over all objects.

\subsection{Qualitative Results}

\paragraph{Fidelity and Consistency.} 
Fig.~\ref{fig:question}(a) illustrates the difference between placing a ship in the requested box and rendering it recognizably: the ReInsGen sample shows a distinct hull outline and visible deck detail. Fig.~\ref{fig:qualitative_results}(b) shows two vehicles in the requested left-to-right order, both aligned with the road. In Fig.~\ref{fig:qualitative_results}(d), all three aircraft have identifiable wings and fuselages, including the aircraft isolated in the lower box. These examples illustrate two aspects of fidelity in overhead imagery: preserving the shape of each object and placing it consistently with the surrounding roads or terrain.

\paragraph{Controllability of Image Generation.}
Figure~\ref{fig:qualitative_results}(c) tests whether a method can place small courts next to a larger running track. CC-Diff++ renders the track but omits the requested tennis courts, whereas ReInsGen renders both the track and the adjacent courts. In panels (d) and (e), GLIGEN and ReInsGen both follow the requested counts, generating three aircraft in (d) and four baseball fields in (e).

\subsection{Quantitative Results}
\begin{table}[t]
  \centering
  {
  \small
  \setlength{\tabcolsep}{2pt}
  \begin{tabular}{@{}lccccc@{}}
    \toprule
    \multirow{2}{*}{Composition}
    & \multirow{2}{*}{Prec.$\uparrow$}
    & \multirow{2}{*}{Rec.$\uparrow$}
    & \multicolumn{3}{c}{Detection AP} \\
    \cmidrule(lr){4-6}
    & & & mAP$\uparrow$ & mAP$_{50}\uparrow$ & mAP$_{75}\uparrow$ \\
    \midrule
    0\% Gen+100\% Real   & 0.736 & 0.486 & 43.2 & 62.8 & 47.4 \\
    20\% Gen+80\% Real  & 0.728 & 0.469 & 42.1 & 61.6 & 46.5 \\
    40\% Gen+60\% Real  & 0.699 & 0.451 & 40.3 & 59.6 & 44.1 \\
    60\% Gen+40\% Real  & 0.671 & 0.430 & 38.4 & 57.3 & 41.8 \\
    80\% Gen+20\% Real  & 0.673 & 0.397 & 36.1 & 55.0 & 39.0 \\
    100\% Gen+0\% Real & 0.615 & 0.286 & 34.9 & 51.2 & 35.5 \\
    \bottomrule
  \end{tabular}
  }
  \caption{Effect of replacing real training images with generated images on downstream detection. Gen and Real give the percentages of generated and real training images.}
  \label{tab:real_gen_ratio}
\end{table}

\paragraph{The Quality of Generated Images.}
Tab.~\ref{tab:quantitative_results} shows that ReInsGen achieves the lowest FID and highest YOLOScore mAP across all four evaluation settings. On DIOR-H, it improves FID from 48.13 with image-grounded GLIGEN to 42.13 and raises mAP from 25.7 to 34.4. The mAP margin over the strongest competing method varies across settings: it is 7.0 points on DIOR-H and 0.4 on DIOR-RSVG. For reference appearance, ReInsGen leads on DIOR-H (R.sim 0.894) and ranks second to MUSE on DOTA (0.923 vs. 0.929). InstanceAssemble achieves the highest image-text CLIPScore on these two datasets (0.2481 and 0.2438, respectively).

\paragraph{Trainability of Remote Sensing Object Detection.} 
We augment the DIOR training set with an equal number of synthetic images, retrain the detector on the combined set, and evaluate on real test images (Table~\ref{tab:trainability}). ReInsGen augmentation raises mAP from 43.2 to 47.8, compared with 46.1 for MS-Diffusion and 45.6 for AeroGen under the same protocol. Precision and recall both improve over real-only training, from 0.736 to 0.762 and from 0.486 to 0.527. The gains of 3.9 points at IoU 0.50 and 4.7 at IoU 0.75 show that the benefit persists under a stricter localization criterion.

\paragraph{Generation with Unannotated Object Instances.}
We construct the reference pool from the original training annotations, then withhold selected classes' boxes and labels from generator supervision. The images are retained, and PDG excludes withheld-class cues from the training descriptions. On DIOR-H, ReInsGen achieves withheld-class mAP of 28.7, 25.5, and 11.4 at masking ratios of 1/4, 2/4, and 3/4, compared with 6.7, 11.4, and 2.7 for AeroGen (Table~\ref{tab:ood}). At the highest ratio, averaging over all classes yields 15.9 for ReInsGen, compared with 11.4 on the withheld classes alone. Figure~\ref{fig:ood} shows DIOR-H examples at each ratio. At 3/4, the gain in withheld-class mAP comes with a higher FID (100.95 vs. 72.31). DOTA reports all-class mAP only, with scores of 11.1 and 5.3 for the same two methods at 3/4.

\paragraph{The Impact of Different Proportions of Data.}
Table~\ref{tab:real_gen_ratio} evaluates replacing real training images with ReInsGen samples. Detection mAP decreases at every replacement step, from 43.2 with all real images to 42.1 at 20\% synthetic, 38.4 at 60\%, and 34.9 with all synthetic images. Over the full range, precision drops from 0.736 to 0.615 and recall from 0.486 to 0.286. The detector therefore misses more real objects as synthetic images take the place of real examples. Together with the augmentation results in Table~\ref{tab:trainability}, this favors retaining the real training set and adding synthetic images.

\begin{table}[t]
  \centering
  \small
  \setlength{\tabcolsep}{4.5pt}
  \begin{tabular}{lccccc}
    \toprule
    Method & FID$\downarrow$ & CLIP$\uparrow$ 
    & mAP$\uparrow$ & mAP$_{50}\uparrow$ & mAP$_{75}\uparrow$ \\
    \midrule
    w/o RefIns & 58.07 & 0.2265 & 28.4 & 46.5 & 30.6 \\
    w/o Category & 61.78 & 0.2443 & 30.4 & 53.2 & 31.8 \\
    w/o Routing & 48.33 & 0.2404 & 31.4 & 54.4 & 32.1 \\
    w/o Adaptive & 50.34 & 0.2342 & 32.5 & 58.6 & 31.9 \\
    w/o PDG & 62.55 & 0.233 & 33.5 & 57.1 & 33.0 \\
    Ours & \textbf{42.13} & \textbf{0.2465} 
    & \textbf{34.4} & \textbf{60.8} & \textbf{35.0} \\
    \bottomrule
  \end{tabular}
  \caption{DIOR-H component ablations. RefIns denotes reference crops, Routing denotes box-aware instance token routing, and Adaptive denotes instance-layer adaptive injection.}
  \label{tab:ablation}
\end{table}
\subsection{Ablation Study}
The DIOR-H ablations in Table~\ref{tab:ablation} separate the contributions of appearance, category, and spatial conditioning. Removing reference crops gives the largest drop in mAP (34.4 to 28.4), while removing category conditioning raises FID from 42.13 to 61.78. Disabling box-aware routing lowers mAP$_{50}$ from 60.8 to 54.4, consistent with weaker alignment to the input boxes. The reference stream remains available in this variant, so the drop measures the effect of the spatial bias with reference information still present. Removing the layer-wise gates raises FID to 50.34. Removing PDG produces the largest FID increase, from 42.13 to 62.55, yet mAP remains at 33.5. The ranking of components consequently depends on whether the evaluation emphasizes object recognition or image fidelity.

\begin{table}[t]
  \centering
  \small
  \setlength{\tabcolsep}{2.5pt}
  \begin{tabular}{@{}lcccccc@{}}
    \toprule
    Setting & FID$\downarrow$ & CLIP$\uparrow$ & R.sim$\uparrow$ & mAP$\uparrow$ & mAP$_{50}\uparrow$ & mAP$_{75}\uparrow$ \\
    \midrule
    Full pool & 42.13 & 0.247 & 0.894 & 34.4 & 60.8 & 35.0 \\
    \midrule
    LQ & 43.14 & 0.232 & 0.889 & 33.9 & 60.6 & 34.0 \\
    MM & 45.87 & 0.231 & 0.797 & 33.0 & 59.4 & 32.8 \\
    CD & 76.96 & 0.234 & 0.884 & 31.8 & 52.9 & 33.5 \\
    \midrule
    1-shot & 47.83 & 0.231 & 0.894 & 30.4 & 54.7 & 30.7 \\
    5-shot & 45.76 & 0.232 & 0.886 & 32.2 & 57.7 & 31.9 \\
    10-shot & 45.66 & 0.232 & 0.895 & 32.5 & 58.1 & 32.3 \\
    \bottomrule
  \end{tabular}
  \caption{DIOR-H reference sensitivity. Full pool denotes the original training pool. The detection columns report YOLOScore with the same fixed detector in all settings.}
  \label{tab:reference_sensitivity}
\end{table}

\paragraph{Reference Sensitivity.}
In Tab.~\ref{tab:reference_sensitivity}, we fix the generator and vary its inference references. For low-quality references (LQ), each crop undergoes Gaussian blur, noise, or $4\times$ downsampling with equal probability. LQ changes mAP by only 0.5 points. Replacing each crop with a different-class crop with probability 0.5 (MM) lowers R.sim from 0.894 to 0.797. Using same-class DOTA training crops for shared classes (CD) yields R.sim of 0.884, yet FID rises from 42.13 to 76.96. For each pool size we average over three independently sampled pools. Mean mAP reaches 30.4, 32.2, and 32.5 with one, five, and ten training crops per class, so increasing the pool produces diminishing gains.

\section{Conclusion}
We propose ReInsGen, a reference-instance-guided layout-to-image framework for remote sensing imagery. By using reference instances as visual appearance priors, ReInsGen improves object fidelity, semantic consistency, and spatial controllability, while supporting generation from training reference crops for classes withheld from category-layout supervision. The framework combines a Condition Encoder with Three-Branch Fusion Attention, incorporating BBox-Aware Instance Token Routing for spatial correspondence and Instance-Layer Adaptive Injection for layer-wise condition fusion. We further introduce a Prior-Guided Description Generation workflow to produce informative scene descriptions from annotations. Across four evaluation settings, ReInsGen achieves the lowest FID and highest YOLOScore mAP among the methods compared. On DIOR, augmenting real training data with generated images raises downstream detection mAP from 43.2 to 47.8. The robustness results also show where reference selection matters. Mismatched crops reduce appearance agreement, and using same-class references from another dataset raises FID on the target domain.

\section*{Acknowledgments}
This work was supported in part by the Joint Funds of the National Natural Science Foundation of China (U22B2054), the National Natural Science Foundation of China (62076192, 62276199, 62431020 and 62276201), the 111 Project, the Program for Cheung Kong Scholars and Innovative Research Team in University (IRT 15R53), the Science and Technology Innovation Project from the Chinese Ministry of Education.

\bibliography{aaai2027}


\end{document}